\documentclass[10pt,twocolumn,letterpaper]{article}
\usepackage[pagenumbers]{cvpr}
\usepackage[T1]{fontenc}
\usepackage{microtype}
\usepackage{array}
\usepackage{placeins}
\newcommand{\R}{\mathbb{R}}
\definecolor{cvprblue}{rgb}{0.21,0.49,0.74}
\usepackage[breaklinks,colorlinks,allcolors=cvprblue]{hyperref}
\hypersetup{
  pdftitle={Benchmarking and Bridging Cross-Platform Shifts in mmWave Human Radar Pose Estimation},
  pdfauthor={Haobo Wang, Minghao Dai, Bo Liang, Qian Li, Yubo Wang, Hongyue Xu, Fengzhi Shao, Lin Gu, Chenren Xu}
}

\title{Benchmarking and Bridging Cross-Platform Shifts\\
  in mmWave Human Radar Pose Estimation}

\author{%
  Haobo Wang\textsuperscript{1}\quad
  Minghao Dai\textsuperscript{2}\quad
  Bo Liang\textsuperscript{1}\quad
  Qian Li\textsuperscript{3}\quad
  Yubo Wang\textsuperscript{4}\\[2pt]
  Hongyue Xu\textsuperscript{5}\quad
  Fengzhi Shao\textsuperscript{4}\quad
  Lin Gu\textsuperscript{5}\quad
  Chenren Xu\textsuperscript{1,*}\\[6pt]
  {\normalsize
    \textsuperscript{1}\,Peking University\quad
    \textsuperscript{2}\,Beijing University of Posts and Telecommunications\quad
    \textsuperscript{3}\,Johns Hopkins University}\\
  {\normalsize
    \textsuperscript{4}\,University of Electronic Science and Technology of China\quad
    \textsuperscript{5}\,Tohoku University}\\[3pt]
{\normalsize\textsuperscript{*}\,Corresponding author: chenren@pku.edu.cn}%
}

\begin{document}
\maketitle
\begin{abstract}
Millimeter-wave (mmWave) radar offers a promising solution for privacy-preserving 3D human pose estimation, yet its generalization across heterogeneous radar platforms remains largely underexplored.
In this work, we establish the \textbf{first three-vendor} mmWave radar pose benchmark for zero-shot cross-platform transfer, supported by a corpus of approximately 483K native radar frames across three distinct commercial radar platforms (TI, BGT60, and Calterah) and five participants, enabling systematic zero-shot evaluation across unseen platforms, subjects, and actions.
Our cross-platform analysis reveals substantial shifts in point density, native frame rates, and uncalibrated return intensities. Aggregating multi-frame windows compensates for single-frame sparsity but mixes consecutive motion states, leaving query-time pose evidence implicit.
Motivated by these observations, we propose \textbf{AnCo-Pose}, an anchor--context framework that jointly encodes a physical $600\,\text{ms}$ window and its center-frame subset.
Specifically, pairing spatiotemporal context with a temporal anchor balances temporal coverage and query-time specificity, multi-scale learned joint queries capture complementary spatial structure, and within-window intensity ranking mitigates hardware-dependent variations in signal reflectivity.
Extensive experiments and ablations demonstrate that AnCo-Pose achieves state-of-the-art accuracy under strict cross-platform transfer, consistently outperforming existing point-cloud and radar-based approaches by reducing mean per-joint position error (MPJPE) by 7.08\,mm on the primary Std-15 benchmark and 10.02\,mm on the auxiliary Ext-9 set.
Our benchmark and method provide a solid foundation for studying robust radar-based human pose estimation across heterogeneous sensing platforms.
We plan to publicly release the dataset and code to facilitate reproducibility and future research.
\end{abstract}
\section{Introduction}
\label{sec:intro}
\begin{figure}[!t]
\centering
\includegraphics[width=0.85\columnwidth,trim=0 11bp 0 11bp,clip]{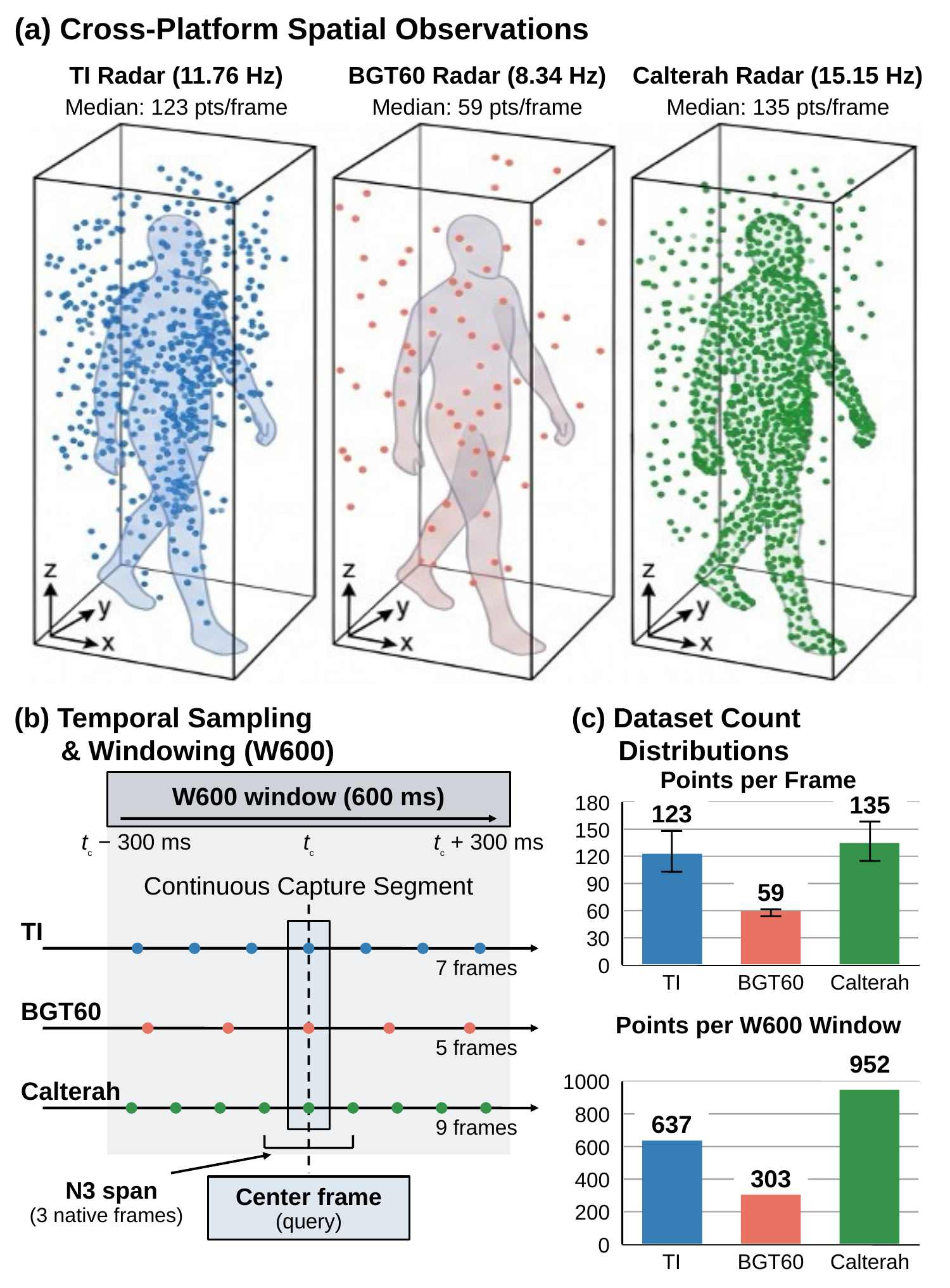}
\caption{Cross-platform radar observations and temporal sampling.
(a) Schematic spatial observations from TI, BGT60, and Calterah radars, with their native frame rates and median point counts.
(b) A 600\,ms recorded-time window (W600), the center query, and three-native-frame grouping (N3).
(c) Raw point counts per frame and diagnostic body-region point counts per W600 window (within $[-1.5,1.5]^3$\,m around the pelvis); error bars denote 25th--75th percentiles.}
\label{fig:hardware_observations}
\label{fig:obs}
\end{figure}

Millimeter-wave (mmWave) radar has emerged as a compelling modality for privacy-preserving, all-weather 3D human pose estimation without relying on optical images at inference~\cite{mmmesh,hupr,mmbody,mmfi,m4human}.
However, most existing approaches implicitly assume a closed-world platform setting, where training and deployment share the exact same radar sensor.
In real-world deployments, migrating across heterogeneous mmWave radar platforms inevitably alters chirp configurations, onboard signal processing pipelines, installation geometries, and body coverage.
Consequently, models trained on one radar system often suffer severe performance degradation when transferred to an unseen target platform.

Figure~\ref{fig:hardware_observations} illustrates platform-dependent point density and temporal sampling.
Achieving robust cross-platform generalization requires overcoming three coupled physical shifts in radar observations:
\textbf{(i) Spatiotemporal density vs.\ motion blur.} Because single-frame radar returns are notoriously sparse and subject to specular dropouts, aggregating multi-frame temporal windows is essential to recover missing body parts. Yet, merging frames over time mixes returns from consecutive motion states, leaving the exact query-time pose evidence implicit and blurred.
\textbf{(ii) Heterogeneous native frame rates.} Different radars operate at distinct frame rates (e.g., 8--15\,Hz); thus, a fixed number of native frames spans inconsistent physical durations across platforms, distorting temporal context.
\textbf{(iii) Uncalibrated return intensities.} Radar reflectivity depends heavily on hardware-specific gain and range-compensation algorithms, rendering raw intensity distributions incompatible across platforms.

\begin{figure*}[t]
\centering
\includegraphics[width=0.99\textwidth,trim=0 11bp 0 22bp,clip]{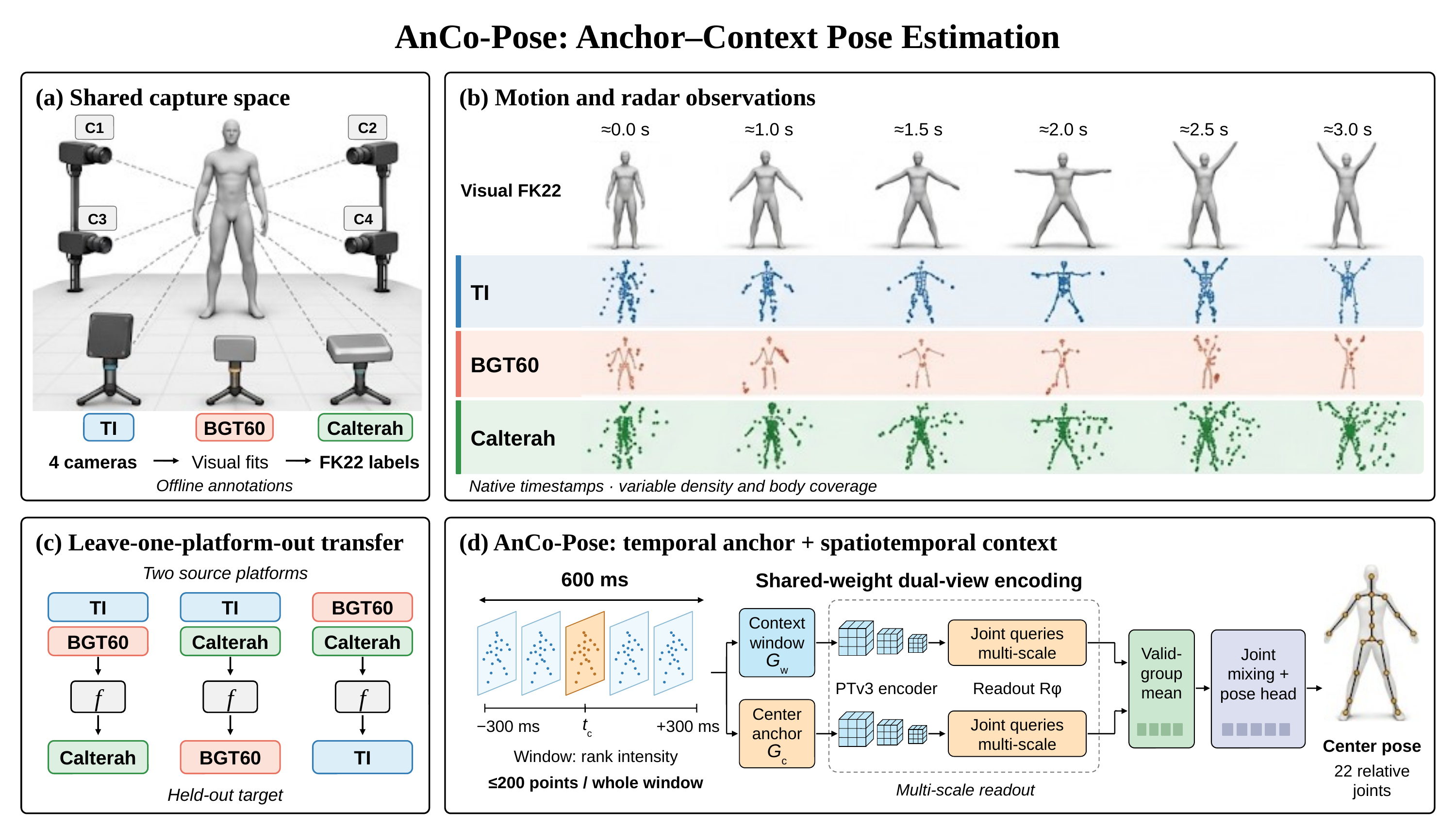}
\caption{\textbf{Cross-platform radar pose estimation with AnCo-Pose.}
(a) Three radar configurations share a capture volume with four cameras providing offline visual FK22 labels.
(b) Illustrative motion and radar observations show platform-dependent point density and body coverage.
(c) Two source platforms train a model evaluated on the excluded target platform, rotating over all three targets.
(d) AnCo-Pose uses shared-weight dual-view encoding of a single-radar 600\,ms context window (at most 200 points) and its center-frame temporal anchor, followed by multi-scale joint queries.
Valid-group features are averaged before joint interaction and center-pose regression.
Inference uses radar observations only; visual annotations provide supervision and evaluation references.
Sensor placement, poses, point clouds, timestamps, and feature visualizations are schematic; measured qualitative examples appear in the supplementary material.}
\label{fig:protocol}
\end{figure*}

To address these challenges, we propose \textbf{AnCo-Pose} (\textbf{An}chor--\textbf{Co}ntext Pose Estimation), a cross-platform framework balancing temporal coverage and query-time specificity.
Instead of grouping a fixed number of frames, AnCo-Pose constructs a 600\,ms physical-time window and converts raw return intensities into within-window relative ranks to reduce hardware-dependent intensity variations.
As illustrated in Fig.~\ref{fig:protocol}d, the center-frame anchor view focuses on pose estimation at the query timestamp, while the temporal-context view aggregates observations across the full window to compensate for sparse and incomplete radar returns.
Both views are encoded using a shared-weight Point Transformer V3 (PTv3) backbone~\cite{ptv3}, followed by multi-scale learned joint queries, feature fusion, and pose regression.

To systematically evaluate cross-platform generalization, we establish the \textbf{first three-vendor} mmWave radar pose benchmark for zero-shot cross-platform transfer, supported by a corpus of approximately 483K native radar frames across three distinct commercial platforms (TI, BGT60, and Calterah) and five participants with multi-view camera annotations.
Under a strict leave-one-platform-out protocol -- where target-platform data, test participants, and evaluation action sequences (Std-15 and the auxiliary Ext-9 set) are completely excluded from parameter fitting -- AnCo-Pose consistently outperforms prior point-cloud and radar-specific baselines.
Using single-radar inputs without ground-truth pelvis conditioning and a matched 200-point budget, AnCo-Pose reduces mean per-joint position error (MPJPE) by 7.08\,mm and 10.02\,mm on the two evaluation action sets relative to PointNet++~\cite{pointnetpp}.
Extensive controlled ablations confirm the complementary benefits of recorded-time window context, within-window intensity ranking, multi-scale joint readout, and explicit center-frame selection.

In summary, our contributions are threefold:
\begin{itemize}
    \item \textbf{First Three-Vendor Benchmark:} We introduce a multi-radar human pose benchmark supported by a large-scale corpus ($\sim$483K native radar frames) spanning three commercial radar platforms from different vendors, complete with rigorous leave-one-platform-out, cross-participant, and cross-action evaluation protocols.
    \item \textbf{AnCo-Pose Architecture:} We propose shared-weight dual-view encoding that integrates physical-time windowing, within-window intensity ranking, and multi-scale joint queries to balance temporal coverage and query-time specificity.
    \item \textbf{Comprehensive Transfer Analysis:} Through strictly controlled ablations, we dissect the mechanisms driving cross-platform transfer and reveal critical trade-offs between joint position accuracy, bone geometry preservation, and temporal smoothness.
\end{itemize}
\section{Related Work}
\label{sec:related}

\noindent\textbf{mmWave Radar Pose Estimation and Benchmarks.}
Radar pose and mesh reconstruction~\cite{mmmesh,hupr} is supported by multimodal benchmarks including mRI~\cite{mri}, mmBody~\cite{mmbody}, and MM-Fi~\cite{mmfi}.
TransHuPR~\cite{transhupr}, milliMamba~\cite{millimamba}, and MVDoppler-Pose~\cite{mvdoppler_pose} fuse multiple radar views to address sparse observations and occlusion.
M4Human~\cite{m4human}introduces a large-scale multimodal mmWave benchmark for human mesh reconstruction, while other studies explore multi-radar sensing ~\cite{dghmesh,dualradarhpe}and cross-dataset generalization~\cite{emdul}. In contrast, our work focuses on cross-vendor hardware shifts, establishing a three-platform benchmark with strict zero-shot cross-platform evaluation using single-radar inputs.

\noindent\textbf{Point-Cloud and Radar-Specific Architectures.}
PointNet++~\cite{pointnetpp} and DGCNN~\cite{dgcnn} learn spatial point features, while Point Transformer V3 (PTv3)~\cite{ptv3} scales attention through serialization.
Temporal modeling spans P4Transformer~\cite{p4transformer}, used by M4Human~\cite{m4human}, and multi-frame radar models such as mmPose-NLP~\cite{mmpose_nlp} and mmPoint-Attention~\cite{mmpoint_attention}.
mmMesh~\cite{mmmesh} and mmDiff~\cite{mmdiff} introduce recurrent and diffusion-based pose models, respectively.
TokenPose~\cite{tokenpose} learns keypoint tokens for image-based pose estimation, while TransHuPR~\cite{transhupr} uses keypoint queries for radar-based 2D pose decoding.
mmPose-FK~\cite{mmpose_fk} imposes skeletal structure through forward kinematics.
AnCo-Pose combines shared-weight dual-view encoding, multi-scale joint readout, and within-window intensity ranking for cross-platform transfer.

\noindent\textbf{Generalization under Distribution Shift.}
WiCompass~\cite{wicompass} studies oracle-driven data scaling, while data expansion using unlabeled radar and LiDAR datasets~\cite{emdul} broadens pose-estimation supervision.
Wave2Body~\cite{wave2body} translates radar tokens into a pretrained body-token representation and evaluates cross-subject and cross-action generalization on M4Human.
Following the evaluation principles of DomainBed~\cite{domainbed} and WILDS~\cite{wilds}, we fix model configurations and exclude target-platform data, test participants, and evaluation action sequences from parameter fitting and normalization statistics.
\FloatBarrier
\section{Cross-Platform Radar Pose Benchmark}
\label{sec:data}

\subsection{Multi-Radar Acquisition and Annotation}
To systematically study hardware-induced distribution shifts, we construct a synchronized multi-radar capture system where three heterogeneous commercial 60\,GHz FMCW radars simultaneously observe a shared capture volume alongside four calibrated optical cameras (Fig.~\ref{fig:protocol}a).
Specifically, the three installed sensing platforms comprise a Texas Instruments IWR6843 evaluation radar (3T4R MIMO, denoted as \textbf{TI}), a Chengdu Duopu 60\,GHz commercial radar module (4T4R MIMO, denoted as \textbf{BGT60}), and a Calterah Rhine-series 60S244-IBM-AiP radar (4T4R Antenna-in-Package MIMO, denoted as \textbf{Calterah}); detailed hardware specifications are provided in the supplementary material.
Raw radar streams are temporally aligned with multi-view visual recordings via archived hardware timestamps and calibrated offsets, while spatial coordinates are transformed into a unified camera coordinate system using fixed extrinsic calibrations and fixed session-level extrinsic translation offsets (detailed in the supplement).
At inference, each model input is constructed strictly from a single radar stream without using ground-truth pelvis locations for point centering or spatial cropping.

Ground-truth 3D human poses are obtained offline by fitting SMPL meshes~\cite{smpl} to the four-camera views and extracting fixed-offset 22-joint forward-kinematic skeletons (FK22) in meters.
These visual annotations provide training supervision, evaluation targets, and offline body-region diagnostics, and are never supplied to the model at inference.
Each recorded radar point is represented as a 5D vector $[x,y,z,v,p]$ encoding registered 3D spatial coordinates, radial velocity, and return intensity.

Our collection contains approximately 613K native radar point-cloud frames from five participants.
The current data inventory comprises approximately 483K frames from annotated action segments and continuous recordings, including approximately 140K TI, 122K BGT60, and 221K Calterah frames.
Frame counts are summed across devices at their native sampling rates.
Every eligible query frame (\emph{legal center}) preserves its available temporal neighborhood strictly within the same recording segment without crossing boundary gaps.
Hardware specifications, approximate per-platform corpus sizes, and action partitions are provided in the supplementary material.

\subsection{Intrinsic Cross-Platform Distribution Shifts}
The following diagnostics are computed on the selected action subset.
Despite operating in the same 60\,GHz band and observing the exact same human motions, variations in antenna packaging, chirp configurations, and onboard CFAR processing induce three coupled distribution shifts across platforms (Fig.~\ref{fig:obs}):

\noindent\textbf{Spatial Density Discrepancy.}
Native spatial density varies substantially across sensors (Fig.~\ref{fig:obs}a,c): median raw points per frame are 123 for TI, 59 for BGT60, and 135 for Calterah.
When accumulating returns over a uniform $600\,\text{ms}$ physical interval (\textbf{W600}) within the $[-1.5,1.5]^3$\,m diagnostic body volume (Fig.~\ref{fig:obs}b,c), median point counts reach 637 (TI), 303 (BGT60), and 952 (Calterah) -- representing more than a $3.1\times$ foreground density gap between Calterah and BGT60.
Consequently, models trained on dense radar streams must contend with severe foreground point dropouts when transferred to sparser target platforms.

\noindent\textbf{Native Frame-Rate Discrepancy.}
Because the three platforms stream at distinct native frame rates (11.76\,Hz for TI, 8.34\,Hz for BGT60, and 15.15\,Hz for Calterah; Fig.~\ref{fig:obs}a), grouping a fixed number of consecutive frames (e.g., a 3-frame neighborhood \textbf{N3}, Fig.~\ref{fig:obs}b) spans inconsistent physical durations of 210, 240, and 132\,ms, respectively.
Conversely, bounding observations by a fixed $600\,\text{ms}$ physical interval (\textbf{W600}) enforces a consistent temporal horizon across platforms, encompassing a median of 7, 5, and 9 native frames for TI, BGT60, and Calterah (with realized spans of 590, 480, and 528\,ms governed by native frame intervals).

\noindent\textbf{Uncalibrated Attribute Scales.}
Because receiver gains, range-compensation curves, and onboard point-filtering thresholds differ across radar platforms, raw reflectivity values $p$ exhibit incompatible numerical ranges and distributions across the three radars, motivating our platform-agnostic attribute alignment in Sec.~\ref{sec:rh_ptv3_input}.
Finally, automated verification confirms file-hash integrity, finite coordinates, monotonic timestamps, consecutive frame indices, and non-zero bone lengths within the selected action subset (see supplement).

\subsection{Benchmark Protocols and Generalization Splits}
\label{sec:splits}
The study protocol was reviewed and approved by the Institutional Review Board (IRB).
All five participants (anonymized as P1--P5) provided written informed consent prior to data collection.
To rigorously evaluate zero-shot generalization across unseen subjects, actions, and platforms, we enforce strict separation across three axes:

\noindent\textbf{Cross-Participant Splits.}
Our primary protocol adopts a fixed four-train/one-test split, training on four participants (P1--P4) and evaluating on the held-out participant (P5) across all main comparisons and ablations.
To further stress-test robustness under reduced subject diversity, we also evaluate across all six complementary two-train/two-test auxiliary splits enumerated from the P1--P4 cohort.

\noindent\textbf{Cross-Action Partitions.}
To evaluate cross-action generalization, the 30 standard full-body actions (A01--A30) are partitioned into a fixed 15-action training set (\textbf{Train-15}) and a disjoint 15-action standard evaluation set (\textbf{Std-15}).
Std-15 serves as the primary benchmark for joint cross-participant, cross-action, and cross-platform generalization.
We additionally evaluate on an auxiliary set of nine held-out elementary actions (\textbf{Ext-9}, A32--A40; A31 excluded), whose motion patterns are similar to the training repertoire.
Exact action descriptions and legal-center boundary rules are detailed in the supplement.

\noindent\textbf{Cross-Platform Transfer Protocols.}
Our primary \emph{leave-one-platform-out} (two-source) protocol trains on two source radars and evaluates zero-shot on the excluded target radar, rotating across all three platforms (Fig.~\ref{fig:protocol}c).
Target-platform observations, held-out test participants, and evaluation action sequences (Std-15 and Ext-9) are strictly excluded from parameter fitting and normalization statistics, which are computed solely on permitted source-training data.
All comparisons use matched optimizer updates and sampled center counts.
\FloatBarrier
\section{AnCo-Pose: Anchor--Context Pose Estimation}
\label{sec:rh_ptv3}

\begin{figure*}[t]
\centering
\includegraphics[width=0.95\textwidth,trim=0 9bp 0 9bp,clip]{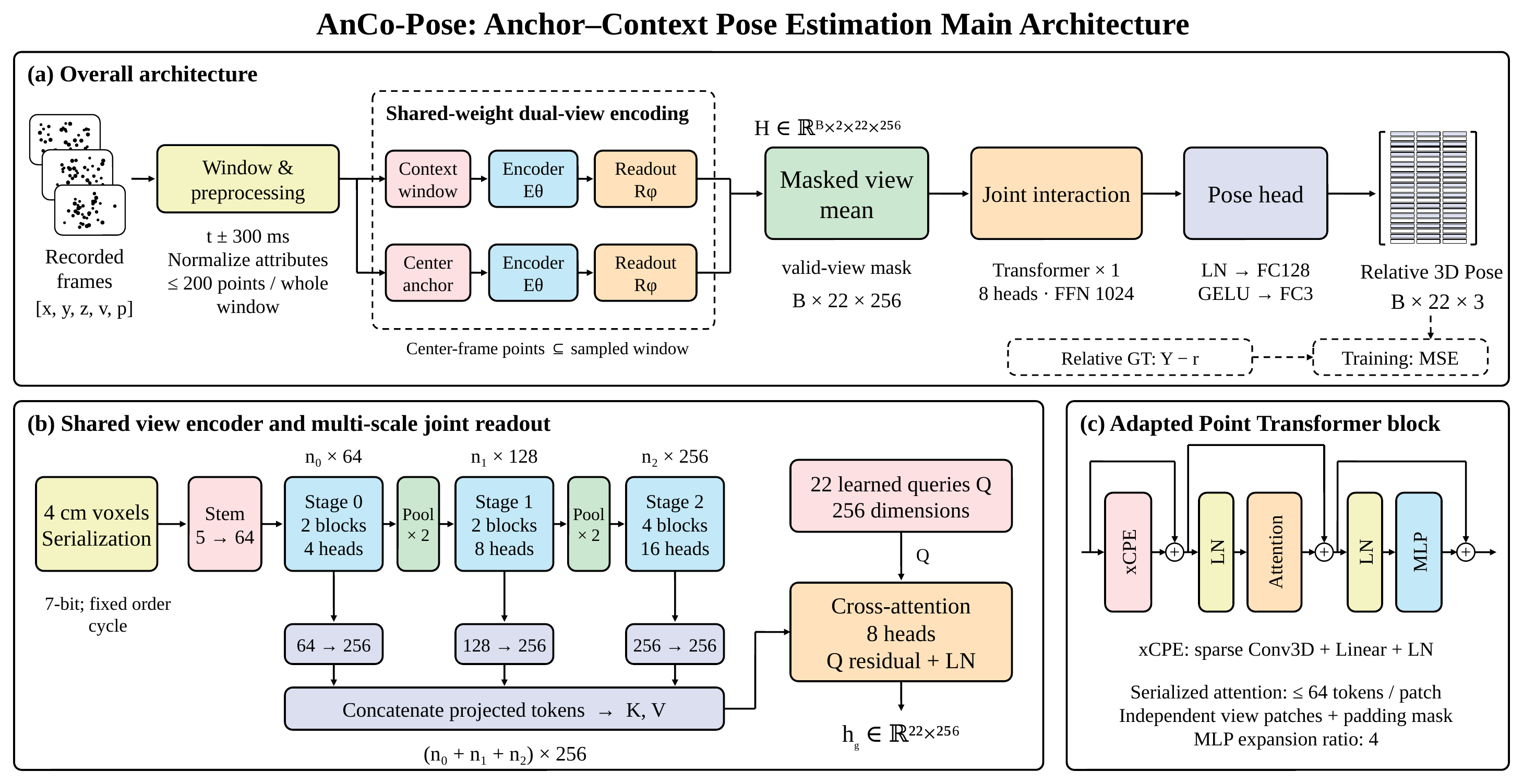}
\caption{\textbf{AnCo-Pose architecture.}
(a) A single radar supplies a 600\,ms window sampled to at most 200 points, without ground-truth pelvis input, as in the main method comparisons.
The window provides spatiotemporal context and its center-frame subset a temporal anchor; both views share the encoder and joint readout without adding observations.
Valid-group feature averaging, joint interaction, and coordinate regression yield 22 root-relative 3D joints.
The GT-relative skeleton supplies the training target only.
(b) Three encoder scales are projected to 256 dimensions and read by 22 learned joint queries.
(c) The adapted PTv3 block uses conditional positional encoding, masked serialized attention, and residual connections.}
\label{fig:rh_ptv3_architecture}
\end{figure*}

\textbf{AnCo-Pose} combines the \emph{full window} as spatiotemporal context with its \emph{center-frame subset} as a temporal anchor (Fig.~\ref{fig:rh_ptv3_architecture}). Shared-weight dual-view encoding uses a Point Transformer V3 (PTv3) backbone~\cite{ptv3}, followed by multi-scale learned joint queries, feature fusion, and 3D pose regression.

\subsection{Window Construction and Attribute Alignment}
\label{sec:rh_ptv3_input}
For a query time $t_c$, the physical-time window W600 gathers native frames in the same recording segment satisfying $|t-t_c|\leq 0.3$\,s. Each point contains registered coordinates, radial velocity, intensity $[x,y,z,v,p]$, and its frame index. We uniformly sample without replacement at most $P$ points from this uncropped single-radar window ($N\le P$; $P=200$ by default), without ground-truth pelvis centering or cropping (Sec.~\ref{sec:data}).

Velocity $v$ is standardized using the source-training median and interquartile range (IQR) and clipped to $[-10,10]$. To mitigate hardware-dependent reflectivity shifts, within-window intensity ranking maps intensities to $[-1, 1]$ via $p'_i = 2\bar{r}_i/(N-1) - 1$,
where $\bar{r}_i \in [0, N-1]$ is the zero-based average rank of $p_i$ (with ties averaged) among the $N$ sampled window points ($p'_i=0$ if $N\le 1$). Ranks are computed across the full sampled window prior to group branching, preserving a unified five-channel input interface $[x,y,z,v',p']$.

\subsection{Shared-Weight Dual-View Encoding}
\label{sec:rh_ptv3_encoder}
For normalized points $\mathcal{P}$ with frame indices $f(i)$, the two views use point groups $\mathcal{G}_w = \mathcal{P}$ and $\mathcal{G}_c = \{\mathbf{p}_i \in \mathcal{P} : f(i) = c\}$. Reusing center-frame points adds no observations: $\mathcal{G}_w$ provides spatiotemporal context, while $\mathcal{G}_c$ supplies the temporal anchor.

Within each group $g \in \{w, c\}$ independently, points are voxelized at a $4$\,cm resolution by averaging features within occupied voxels. Both groups are then processed by a weight-sharing PTv3 encoder~\cite{ptv3} across three spatial stages connected by serialized pooling. Masked serialized attention is computed independently within each group to exclude padded tokens, yielding multi-scale token features $\{\mathbf{F}_{bg}^{(s)}\}_{s=0}^{2}$ for sample $b$ and group $g$.

\subsection{Multi-Scale Joint Readout and Pose Regression}
\label{sec:rh_ptv3_readout}
\label{sec:rh_ptv3_head}
\label{sec:rh_ptv3_scope}
For each sample $b$ and group $g$, we project all three encoder stages to $D=256$ channels and concatenate their tokens:
\begin{equation}
\mathbf{Z}_{bg} = \operatorname{Concat}_{\mathrm{tokens}}\Big(\big\{\mathbf{F}_{bg}^{(s)}\mathbf{W}_s + \mathbf{b}_s\big\}_{s=0}^{2}\Big).
\end{equation}
A shared set of $J=22$ learnable joint queries $\mathbf{Q} \in \R^{J\times D}$ attends to foreground body features from each group via 8-head cross-attention (MHA) and LayerNorm (LN):
\begin{equation}
\mathbf{H}_{bg} = \operatorname{LN}\big[\mathbf{Q} + \operatorname{MHA}(\mathbf{Q}, \mathbf{Z}_{bg}, \mathbf{Z}_{bg})\big] \in \R^{J\times D}.
\end{equation}
Let $m_{bg} \in \{0,1\}$ indicate whether group $g$ of sample $b$ is non-empty, with $M_b = \sum_{g\in\{w,c\}} m_{bg}$. We fuse the valid group representations via masked averaging:
\begin{equation}
\overline{\mathbf{H}}_b = \begin{cases}
M_b^{-1}\sum_{g\in\{w,c\}} m_{bg}\mathbf{H}_{bg}, & M_b > 0, \\
\mathbf{E}_{\mathrm{empty}}, & M_b = 0,
\end{cases}
\label{eq:rh_masked_mean}
\end{equation}
where $\mathbf{E}_{\mathrm{empty}} \in \R^{J\times D}$ is a learned fallback embedding, ensuring that an empty center frame does not dilute the window representation.

Finally, the fused features $\overline{\mathbf{H}}_b$ are refined by a single pre-normalized Transformer self-attention layer (8 heads, 1024-dim FFN) to model kinematic joint dependencies, followed by an MLP regression head ($\text{LN} \to \text{FC}_{128} \to \text{GELU} \to \text{FC}_3$) that directly predicts the 3D root-relative joint coordinates $\widehat{\mathbf{Y}}_b \in \R^{J\times 3}$. Given the ground-truth FK22 skeleton $\mathbf{Y}_c \in \R^{J\times3}$ and its pelvis position $\mathbf{r}_c \in \R^3$, we define the root-relative supervision target as $\widetilde{\mathbf{Y}}_c = \mathbf{Y}_c - \mathbf{1}_{J}\mathbf{r}_c^{\mathsf{T}}$ and train the network end-to-end by minimizing the coordinate mean squared error (MSE): $\mathcal{L} = \frac{1}{3BJ}\sum_{b=1}^{B}\sum_{j=1}^{J} \|\widehat{\mathbf{y}}_{bj} - \widetilde{\mathbf{y}}_{bj}\|_2^2$. Architectural hyperparameters and ablation control variants are detailed in Sec.~\ref{sec:experiments} and the supplementary material.
\FloatBarrier
\section{Experiments}
\label{sec:experiments}

\subsection{Experimental Setup}
\noindent\textbf{Training Protocol.}
Unless otherwise specified, models are trained for 32k updates with a batch size of 32 using AdamW (learning rate $10^{-4}$, weight decay 0.01), a 1,000-step linear warmup, cosine annealing to $10^{-6}$, gradient clipping at 1.0, and FP32 coordinate MSE loss.
Each training run samples 1,024,000 legal centers with replacement.
Primary four-train/one-test and six-split auxiliary evaluations both use three seeds (62/63/64) at the fixed 32k endpoint, reusing source-domain statistics without target adaptation.
For the two-stage mmDiff baseline~\cite{mmdiff}, we allocate 16k updates for coarse pose pre-estimation followed by 16k updates for conditional diffusion refinement (using Adam and stage-specific losses as detailed in the supplement), matching the total 32k update budget.

\noindent\textbf{Baselines.}
We benchmark AnCo-Pose against both general point-cloud architectures (PointNet++~\cite{pointnetpp} and DGCNN~\cite{dgcnn}) and state-of-the-art radar-specific pose estimators, including a WiCompass-based reference~\cite{wicompass}, M4Human's P4 spatiotemporal backbone~\cite{m4human,p4transformer}, mmMesh~\cite{mmmesh}, and mmDiff~\cite{mmdiff}.
All baselines use uncropped single-radar inputs under matched point budgets and unified root-relative FK22 supervision (adaptation details in the supplement).
All models are evaluated under fixed hyperparameter configurations across all target platforms, seeds, action sets, and metrics.

\noindent\textbf{Evaluation Metrics.}
We report Mean Per-Joint Position Error (MPJPE, in mm) directly between the 22 radar-predicted joints and the root-relative FK22 targets defined in Sec.~\ref{sec:rh_ptv3_readout}, without post-hoc pelvis re-centering, alongside Procrustes-Aligned MPJPE (PA-MPJPE, fitting per-pose scale, rotation, and translation).
We also report Percentage of Correct Keypoints at 150\,mm ($\text{PCK150}$, in \%).
To assess structural and temporal fidelity, we measure Mean Absolute Error of bone lengths (Bone MAE, in mm) and root-aligned (RA) joint acceleration error (in $\text{m/s}^2$) over valid consecutive frame triples within the same recording segment.
Within each seed, frame-level errors are first averaged per action, then macro-averaged equally across actions and target radar platforms for the held-out participant.
Reported standard deviations ($\pm$) reflect sample SD across seed-level macro means.

\begin{table*}[t]
\centering
\small
\setlength{\tabcolsep}{3pt}
\caption{Main two-source transfer results with four training participants and one held-out participant (three seeds), all at a 200-point input-window cap.
All methods predict relative FK22 directly from single-radar inputs without GT-pelvis conditioning; external methods use adaptations to the common preprocessing and supervision.
For unseen standard actions (Std-15), columns report MPJPE/PA-MPJPE and bone MAE in mm, PCK150 in percent, and root-aligned body21 acceleration error in m/s$^2$.
Ext-9 reports MPJPE on the auxiliary set of elementary actions (A32--A40).
Other point budgets are compared in the supplementary material.
$\pm$ is SD of seed-level macro means.
Best and second-best means in each metric column are bold and underlined, respectively.}
\label{tab:main}
\begin{tabular*}{\textwidth}{@{\extracolsep{\fill}}lrrrrrr@{}}
\toprule
Method & Std-15 MPJPE $\downarrow$ & PA-MPJPE $\downarrow$ & PCK150 $\uparrow$ & Bone $\downarrow$ & Accel. $\downarrow$ & Ext-9 MPJPE$\downarrow$ \\
\midrule
WiCompass-based & 148.28\,\textpm\,4.61 & 114.19\,\textpm\,2.55 & 64.89 & \textbf{13.87} & \underline{8.67} & 134.25\,\textpm\,4.89 \\
PointNet++ & \underline{142.53\,\textpm\,0.19} & \underline{110.78\,\textpm\,0.10} & \underline{66.06} & 23.86 & \textbf{8.62} & \underline{127.34\,\textpm\,0.19} \\
DGCNN & 145.73\,\textpm\,1.17 & 112.69\,\textpm\,0.82 & 64.25 & 25.89 & 9.92 & 128.12\,\textpm\,2.01 \\
M4Human/P4 & 154.18\,\textpm\,1.78 & 117.52\,\textpm\,1.17 & 63.58 & \underline{15.63} & 16.95 & 135.39\,\textpm\,1.54 \\
mmMesh/FK22 & 149.85\,\textpm\,1.80 & 114.19\,\textpm\,0.82 & 64.37 & 16.17 & 13.47 & 137.94\,\textpm\,3.39 \\
mmDiff/FK22 & 151.60\,\textpm\,4.83 & 113.24\,\textpm\,1.33 & 63.03 & 19.98 & 9.00 & 138.20\,\textpm\,4.07 \\
AnCo-Pose & \textbf{135.45\,\textpm\,0.32} & \textbf{106.49\,\textpm\,0.58} & \textbf{68.86} & 17.94 & 9.44 & \textbf{117.32\,\textpm\,0.56} \\
\bottomrule
\end{tabular*}
\end{table*}
\begin{figure}[t]
\centering
\includegraphics[width=0.99\columnwidth,trim=0 10bp 0 0,clip]{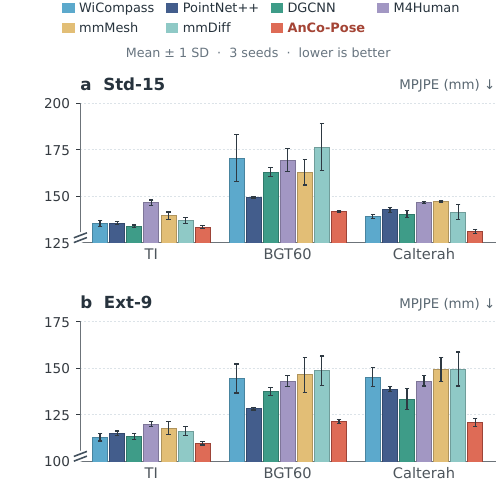}
\caption{\textbf{Pose error across target radar platforms.}
Bars show mean MPJPE and error bars show $\pm1$ sample SD across three seeds on the primary four-train/one-test split at 200 points.
Each target is excluded from training.
The vertical axes start at 125/100\,mm for Std-15/Ext-9, with breaks marked.
Lower is better; complete values are in the supplement.}
\label{fig:target_platforms}
\end{figure}
\begin{table*}[t]
\centering\small
\setlength{\tabcolsep}{3pt}
\caption{Input, intensity, and readout ablations on the primary four-train/one-test split, using seeds 62/63/64 and 32k updates.
Entries are MPJPE mean $\pm$ sample SD of seed-level macro means (mm).
Panels (a--c) share the full-model reference; only the indicated component varies.
Scales specifies all encoder stages or the last stage.
Center-frame and equally sized random subsets reuse the sampled 600\,ms window; the point cap applies before grouping, with shared encoder and readout weights.
Intensity ranks are computed before grouping.
No intensity zeros that channel; source-normalized raw intensity uses the source-training median and IQR.
Uniform attention retains V/O projections and attention-weight dropout.}
\label{tab:ablation_inputs}
\label{tab:ablation}
\label{tab:ablation_readout}
\label{tab:readout}
\begin{tabular*}{\textwidth}{@{\extracolsep{\fill}}lllrr@{}}
\toprule
Configuration / readout & Intensity representation & Scales & Std-15 MPJPE $\downarrow$ & Ext-9 MPJPE $\downarrow$ \\
\midrule
\textbf{AnCo-Pose (full model)} & Within-window rank & All & $135.45\pm0.32$ & $117.32\pm0.56$ \\
\midrule
\multicolumn{5}{l}{\textit{(a) Input configuration: intensity ranking fixed}} \\
Center frame only & Within-window rank & All & $151.35\pm0.39$ & $141.57\pm0.69$ \\
Full window only & Within-window rank & All & $143.28\pm3.26$ & $123.99\pm1.98$ \\
Window with random subset & Within-window rank & All & $141.56\pm0.59$ & $122.71\pm0.17$ \\
\midrule
\multicolumn{5}{l}{\textit{(b) Intensity representation: fixed input}} \\
Window with center frame & No intensity & All & $140.93\pm1.20$ & $123.96\pm1.41$ \\
Window with center frame & Source-normalized raw & All & $144.80\pm1.40$ & $125.41\pm1.65$ \\
\midrule
\multicolumn{5}{l}{\textit{(c) Readout and scales: fixed input and intensity ranking}} \\
Learned attention & Within-window rank & Last & $162.19\pm2.94$ & $131.88\pm1.20$ \\
Plain mean pooling & Within-window rank & All & $174.61\pm3.29$ & $136.76\pm2.04$ \\
Uniform attention (V/O) & Within-window rank & All & $178.94\pm0.22$ & $138.98\pm0.39$ \\
\bottomrule
\end{tabular*}
\end{table*}

\subsection{Main Accuracy and Cross-Platform Variation}
As shown in Table~\ref{tab:main}, AnCo-Pose consistently outperforms all competing baselines on both the primary \textbf{Std-15} benchmark and the auxiliary \textbf{Ext-9} set under a matched 200-point budget.
Specifically, AnCo-Pose achieves $135.45\pm0.32$\,mm MPJPE on Std-15 and $117.32\pm0.56$\,mm on Ext-9, surpassing the strongest baseline, PointNet++, by 7.08\,mm and 10.02\,mm, respectively, while also attaining the best PA-MPJPE ($106.49\pm0.58$\,mm) and $\text{PCK150}$ (68.86\%).
Notably, prior radar-specific architectures (M4Human/P4, mmMesh, and mmDiff) yield higher cross-platform errors (149.85--154.18\,mm on Std-15) than general spatial encoders like PointNet++ and DGCNN.
This suggests that specialized temporal or generative priors tailored to a single radar configuration are prone to overfitting source-domain point densities and frame rates, whereas AnCo-Pose's physical-time windowing and shared-weight dual-view encoding generalize more effectively across platform shifts.

Figure~\ref{fig:target_platforms} breaks down transfer performance by held-out target radar at $P=200$.
AnCo-Pose achieves the lowest mean MPJPE across all six target-platform and action-set combinations (exact numerical values in the supplement).
On Std-15, transferring to the sparse BGT60 platform yields the highest error for every evaluated method, consistent with the severe dense-to-sparse shift from TI and Calterah to BGT60 (Fig.~\ref{fig:obs}c).
On the Ext-9 actions, the most challenging target varies by model architecture (with Calterah yielding higher errors for several baselines), yet AnCo-Pose consistently maintains the lowest error on every target platform.

\begin{table}[t]
\centering
\caption{Temporal aggregation ablation for AnCo-Pose on the primary four-train/one-test split at $P=200$ (seeds 62/63/64).
Entries are MPJPE mean $\pm$ sample SD in mm; lower is better.
N3 groups three consecutive native frames; W400, W600, and W800 bound context using physical-time windows of 400, 600, and 800\,ms, respectively.}
\label{tab:temporal_window}
\footnotesize
\setlength{\tabcolsep}{8pt}
\begin{tabular}{lcc}
\toprule
Aggregation & Std-15 MPJPE$\downarrow$ & Ext-9 MPJPE$\downarrow$ \\
\midrule
N3 (3 native frames) & $137.77\pm1.05$ & $119.90\pm0.52$ \\
W400 ($400\,\text{ms}$) & $136.88\pm0.58$ & $120.15\pm0.54$ \\
\textbf{W600 ($600\,\text{ms}$, default)} & $\mathbf{135.45\pm0.32}$ & $\mathbf{117.32\pm0.56}$ \\
W800 ($800\,\text{ms}$) & $139.91\pm2.43$ & $121.99\pm0.74$ \\
\bottomrule
\end{tabular}
\end{table}
\subsection{Ablation Study}
Table~\ref{tab:ablation} evaluates input configurations, intensity representations, and readout designs under a shared experimental setting, with matched seeds, source statistics, and sampled window observations.

\noindent\textbf{Temporal Anchor and Spatiotemporal Context.}
With intensity ranking fixed (Table~\ref{tab:ablation}a), the full model achieves the lowest error on both Std-15 and Ext-9. Encoding the full 600\,ms window instead of only its retained center-frame points reduces MPJPE by 8.07/17.58\,mm, confirming that multi-frame context is vital for compensating single-frame radar sparsity. Remarkably, augmenting the full window with a cardinality-matched random subset lowers Std-15/Ext-9 error by 1.72/1.28\,mm relative to the window alone, demonstrating that a dual-branch encoding inherently regularizes spatial feature learning. Explicitly routing the query-time center frame to the second branch yields a further reduction of 6.11/5.39\,mm over the random-subset variant. Given that many frames involve slow torso motion where random and center subsets overlap spatially, this consistent gain confirms the value of explicit query-time pose anchoring.

\noindent\textbf{Platform-Agnostic Intensity Representation.}
Fixing the full input configuration and readout (Table~\ref{tab:ablation}b), we compare within-window intensity ranking against dropping intensity and using source-standardized raw intensity. Notably, feeding source-normalized raw intensity increases MPJPE to $144.80$/$125.41$\,mm, performing even worse than completely discarding the intensity channel ($140.93$/$123.96$\,mm). This confirms that uncalibrated radar reflectivity distributions shift severely across radar platforms, causing source-fitted statistics to mislead the encoder at test time. Conversely, converting raw reflectivity into within-window relative ranks successfully bridges this platform gap, reducing Std-15/Ext-9 MPJPE by 5.48/6.64\,mm relative to dropping intensity and by 9.35/8.09\,mm relative to source-normalized raw intensity.

\noindent\textbf{Multi-Scale and Query-Dependent Readout.}
Table~\ref{tab:ablation}c compares readout designs against the shared full-model reference, which achieves $135.45$/$117.32$\,mm on Std-15/Ext-9. Restricting cross-attention to the coarsest encoder stage while retaining the full PTv3 backbone increases MPJPE to $162.19$/$131.88$\,mm, a degradation of 26.74/14.56\,mm. Replacing learned query-token attention weights with plain token averaging or fixed uniform attention weights increases MPJPE by 39.16/19.44\,mm and 43.49/21.66\,mm, respectively. These results support combining multi-scale features with content-dependent joint readout for accurate cross-platform pose regression. Additional diagnostics in the supplement (Table 7) confirm that while similarity-aligned PA-MPJPE remains close across readouts, learned queries are vital for anchoring unaligned pose scale, orientation, and bone geometry.

\subsection{Temporal Window and Budget Analysis}
\label{sec:budget}

\noindent\textbf{Physical-Time Window vs.\ Native Frame Grouping.}
Table~\ref{tab:temporal_window} compares three-native-frame grouping (\textbf{N3}) with physical-time windows of 400, 600, and 800\,ms at a matched 200-point budget.
N3 spans 132--240\,ms across platforms (Fig.~\ref{fig:obs}b), whereas W600 specifies a common temporal horizon and reduces Std-15/Ext-9 MPJPE by 2.32/2.58\,mm relative to N3.
Shortening the window to 400\,ms increases error by 1.43/2.83\,mm, while extending it to 800\,ms increases error by 4.46/4.67\,mm, exceeding N3 on both sets.
The degradation with W800 is consistent with \emph{temporal defocusing}: aggregating observations farther from the query time weakens query-time specificity.
These results support a 600\,ms physical window paired with center-frame anchoring.

\noindent\textbf{Point-Budget Scaling and Cross-Split Robustness.}
Raising $P$ from 200 to 400 reduces Std-15/Ext-9 MPJPE by 0.90/1.09\,mm on the primary split, with diminishing gains between successive budgets.
Mean errors also decrease when averaged over the six auxiliary participant splits (see supplement).

\subsection{Geometric and Temporal Trade-offs}
Table~\ref{tab:main} reveals a trade-off between joint localization accuracy and structural/temporal smoothness.
Despite achieving the best unaligned MPJPE, PA-MPJPE, and $\text{PCK150}$, AnCo-Pose-200 has slightly higher root-aligned acceleration error than PointNet++ (9.44 vs.\ 8.62\,$\text{m/s}^2$) and higher bone-length MAE than WiCompass-based and mmMesh (17.94 vs.\ 13.87/16.17\,mm).
Its per-joint cross-attention dynamically extracts evidence from uncropped, noisy target point clouds, prioritizing per-frame Euclidean joint accuracy at the expense of slight jitter and bone-length variance.
These trade-offs motivate evaluating geometric/temporal consistency alongside MPJPE and incorporating explicit skeletal kinematics~\cite{mmpose_fk} and temporal smoothing in future cross-platform models.
Selected qualitative improvement examples are provided in the supplementary material.
\FloatBarrier
\section{Conclusion}
\label{sec:conclusion}
We presented a five-participant, three-platform radar pose benchmark and \textbf{AnCo-Pose} for cross-platform 3D relative pose estimation directly from single-radar inputs.
AnCo-Pose integrates a physical 600\,ms window, within-window intensity ranking, and shared-weight dual-view encoding of spatiotemporal context and a temporal anchor.
Across unseen target radars, held-out participants, and disjoint evaluation action sets, AnCo-Pose consistently outperforms general point-cloud and radar-specific baselines.
Controlled ablations on the primary four-train/one-test protocol validate each component and show that multi-scale learned joint queries are critical for anchoring unaligned pose scale and orientation.
At the same time, remaining bone-length and acceleration errors highlight the importance of evaluating geometric and temporal fidelity alongside MPJPE.

\paragraph{Limitations.}
While our benchmark captures pronounced sensor-level shifts across three commercial radar platforms, scaling to larger participant cohorts and broader action families is needed to assess population-wide generalization.
Moreover, our formulation regresses root-relative pose using a bidirectional 600\,ms window (with up to 300\,ms of future context), leaving absolute root localization and strictly causal streaming inference for future work.
Integrating explicit skeletal-kinematic and temporal-smoothing priors alongside coordinate regression is a promising next step.
\paragraph{LLM Usage Statement.}
We used OpenAI ChatGPT for language editing, manuscript organization, and feedback on author-written text.
We also used Codex to assist with code implementation, workflow automation scripting for training and evaluation jobs, and experimental log organization.
The authors designed and directed all research and experimental protocols, reviewed all AI-assisted code and schematic artifacts, and verified all reported results, technical claims, and manuscript content against the underlying code and experimental records.
The authors take full responsibility for the final submission.

\end{document}